\documentclass[11pt]{article}

\usepackage[preprint]{acl}

\usepackage{times}
\usepackage{latexsym}

\usepackage[T1]{fontenc}

\usepackage[utf8]{inputenc}

\usepackage{microtype}

\usepackage{inconsolata}

\usepackage{graphicx}

\usepackage{amsfonts,amsmath}
\usepackage{placeins}

\newcommand*{\hm}[1]{#1\nobreak\discretionary{}{\hbox{$\mathsurround=0pt #1$}}{}}

\newcommand{\eps}{\epsilon}
\newcommand{\RR}{\mathbb R}

\newcommand{\NUMbestAlpha}{0.01}
\newcommand{\NUMbestLrScale}{10}

\newcommand{\NUMfullDelta}{1.20}
\newcommand{\NUMfullAvg}{75.89}
\newcommand{\NUMfqDirectAvg}{74.69}
\newcommand{\NUMattnDelta}{1.96}
\newcommand{\NUMattnAvg}{76.65}

\newcommand{\NUMfqDirectMnliM}{67.00$\pm$0.08}
\newcommand{\NUMfqDirectMnliMm}{\textbf{38.78}$\pm$0.10}
\newcommand{\NUMfqDirectImdb}{48.07$\pm$0.79}
\newcommand{\NUMfqSvdMnliM}{\textbf{70.16}$\pm$0.15}
\newcommand{\NUMfqSvdMnliMm}{37.39$\pm$0.75}
\newcommand{\NUMfqSvdImdb}{52.29$\pm$3.17}
\newcommand{\NUMtmtAttnMnliM}{67.49$\pm$0.39}
\newcommand{\NUMtmtAttnMnliMm}{37.85$\pm$0.07}
\newcommand{\NUMtmtAttnImdb}{60.33$\pm$2.38}
\newcommand{\NUMtmtMlpMnliM}{64.80$\pm$0.35}
\newcommand{\NUMtmtMlpMnliMm}{34.93$\pm$0.21}
\newcommand{\NUMtmtMlpImdb}{49.96$\pm$2.97}
\newcommand{\NUMtmtFullMnliM}{69.34$\pm$0.44}
\newcommand{\NUMtmtFullMnliMm}{37.92$\pm$0.32}
\newcommand{\NUMtmtFullImdb}{60.17$\pm$1.78}

\newcommand{\NUMimdbFqDirect}{48.07}
\newcommand{\NUMimdbFull}{60.17}
\newcommand{\NUMimdbAttn}{60.33}
\newcommand{\NUMimdbDeltaFull}{12.10}
\newcommand{\NUMimdbDeltaAttn}{12.26}
\newcommand{\NUMimdbFp}{88.76}

\newcommand{\NUMqdOnlyAvg}{75.85}
\newcommand{\NUMqdOnlyAvgFive}{71.82}
\newcommand{\NUMqdOnlyImdb}{55.70}
\newcommand{\NUMprOnlyAvg}{75.60}
\newcommand{\NUMprOnlyAvgFive}{72.02}
\newcommand{\NUMprOnlyImdb}{57.69}
\newcommand{\NUMavgFiveFqDirect}{69.36}
\newcommand{\NUMavgFiveTmtFull}{72.74}
\newcommand{\NUMavgFiveTmtAttn}{73.39}
\newcommand{\NUMwFourAEightDirectAFour}{81.72}
\newcommand{\NUMwFourAEightSvdAFour}{81.98}
\newcommand{\NUMwFourAEightFullAFour}{81.82}
\newcommand{\NUMwFourAEightAttnAFour}{81.69}
\newcommand{\NUMwFourAEightMlpAFour}{82.06}
\newcommand{\NUMwFourAFourDirectAFour}{81.27}
\newcommand{\NUMwFourAFourSvdAFour}{81.58}
\newcommand{\NUMwFourAFourFullAFour}{81.55}
\newcommand{\NUMwFourAFourAttnAFour}{81.45}
\newcommand{\NUMwFourAFourMlpAFour}{81.54}

\newcommand{\NUMzeroDualAvg}{59.77}
\newcommand{\NUMzeroDualAvgFive}{55.56}

\newcommand{\NUMdiagRows}{1296}

\newcommand{\NUMdiagAttnMseDrop}{33.6}
\newcommand{\NUMdiagFullMseDrop}{31.6}

\newcommand{\NUMstdDirectJointAvg}{75.05}
\newcommand{\NUMstdDirectJointAvgFive}{69.67}
\newcommand{\NUMstdDirectJointImdb}{48.16}
\newcommand{\NUMstdDirectSepAvg}{79.39}
\newcommand{\NUMstdDirectSepAvgFive}{78.79}
\newcommand{\NUMstdDirectSepImdb}{76.38}
\newcommand{\NUMstdTmtFullSepAvg}{80.12}
\newcommand{\NUMstdTmtFullSepAvgFive}{80.96}
\newcommand{\NUMstdTmtFullSepImdb}{84.31}
\newcommand{\NUMstdTmtAttnSepAvg}{80.54}
\newcommand{\NUMstdTmtAttnSepAvgFive}{81.17}
\newcommand{\NUMstdTmtAttnSepImdb}{83.70}
\newcommand{\NUMstdTmtFfnSepAvg}{80.37}
\newcommand{\NUMstdTmtFfnSepAvgFive}{81.02}
\newcommand{\NUMstdTmtFfnSepImdb}{83.59}
\newcommand{\NUMstdQuarotSepAvg}{80.46}
\newcommand{\NUMstdQuarotSepAvgFive}{80.73}
\newcommand{\NUMstdQuarotSepImdb}{81.80}
\newcommand{\NUMstdSpinSepAvg}{80.89}
\newcommand{\NUMstdSpinSepAvgFive}{79.17}
\newcommand{\NUMstdSpinSepImdb}{72.32}
\newcommand{\NUMstdSmoothSepAvg}{53.41}
\newcommand{\NUMstdSmoothSepAvgFive}{54.13}
\newcommand{\NUMstdSmoothSepImdb}{57.03}
\newcommand{\NUMciDirectSepGainFive}{9.11}
\newcommand{\NUMciDirectSepGainFiveLow}{8.99}
\newcommand{\NUMciDirectSepGainFiveHigh}{9.24}
\newcommand{\NUMciTmtDirectSepGainFive}{2.38}
\newcommand{\NUMciTmtDirectSepGainFiveLow}{2.08}
\newcommand{\NUMciTmtDirectSepGainFiveHigh}{2.69}
\newcommand{\NUMciTmtQuarotGainFive}{0.43}
\newcommand{\NUMciTmtQuarotGainFiveLow}{-0.71}
\newcommand{\NUMciTmtQuarotGainFiveHigh}{1.58}
\newcommand{\NUMciTmtSpinGainFive}{1.99}
\newcommand{\NUMciTmtSpinGainFiveLow}{-0.79}
\newcommand{\NUMciTmtSpinGainFiveHigh}{4.77}

\newcommand{\NUMrofFpCore}{73.52}
\newcommand{\NUMrofFpGlue}{63.61}
\newcommand{\NUMrofFpAll}{65.54}
\newcommand{\NUMrofDirectJointCore}{71.50}
\newcommand{\NUMrofDirectJointGlue}{62.00}
\newcommand{\NUMrofDirectJointAll}{63.86}
\newcommand{\NUMrofDirectSepCore}{71.82}
\newcommand{\NUMrofDirectSepGlue}{62.28}
\newcommand{\NUMrofDirectSepAll}{64.18}
\newcommand{\NUMrofFullJointCore}{71.41}
\newcommand{\NUMrofFullJointGlue}{62.43}
\newcommand{\NUMrofFullJointAll}{64.18}
\newcommand{\NUMrofFullSepCore}{71.45}
\newcommand{\NUMrofFullSepGlue}{62.28}
\newcommand{\NUMrofFullSepAll}{64.19}
\newcommand{\NUMrofAttnJointCore}{71.94}
\newcommand{\NUMrofAttnJointGlue}{62.89}
\newcommand{\NUMrofAttnJointAll}{64.55}
\newcommand{\NUMrofAttnSepCore}{72.19}
\newcommand{\NUMrofAttnSepGlue}{63.17}
\newcommand{\NUMrofAttnSepAll}{64.84}
\newcommand{\NUMrofDeltaCore}{0.37}
\newcommand{\NUMrofDeltaGlue}{0.89}
\newcommand{\NUMrofDeltaAll}{0.66}

\newcommand{\NUMavgSevenFqDirect}{65.44}
\newcommand{\NUMavgSevenFqSvd}{63.73}
\newcommand{\NUMavgSevenTmtAttn}{66.33}
\newcommand{\NUMavgSevenTmtMlp}{64.79}
\newcommand{\NUMavgSevenTmtFull}{66.06}
\newcommand{\NUMavgEightFqDirect}{63.27}
\newcommand{\NUMavgEightFqSvd}{62.30}
\newcommand{\NUMavgEightTmtAttn}{65.58}
\newcommand{\NUMavgEightTmtMlp}{62.94}
\newcommand{\NUMavgEightTmtFull}{65.33}

\DeclareMathOperator{\quant}{quant}
\DeclareMathOperator{\diag}{diag}

\title{Two-Matrix Transformation: Post-Training Quantization for Dual-Valued Networks}

\author{
  \normalsize
  \textbf{Vasiliy Alekseev\textsuperscript{1}},
  \textbf{Egor Maximov\textsuperscript{1}},
  \textbf{Alexander Prutko\textsuperscript{1}},
  \textbf{Vadim Abronin\textsuperscript{1}},
  \textbf{Alexander Potemkin\textsuperscript{1}},
\\
  \normalsize
  \textbf{Mikhail Bakulin\textsuperscript{2}},
  \textbf{Maxim Gordeev\textsuperscript{3}},
  \textbf{Alexander Zuev\textsuperscript{2}},
  \textbf{Aleksei Goncharov\textsuperscript{1}}
\\
\\
  \small
  \textsuperscript{1}MIL Team,
  \textsuperscript{2}Independent Researcher,
  \textsuperscript{3}Nizhny Novgorod State Technical University named after R.\,E.~Alekseev
}

\begin{document}
\maketitle
\begin{abstract}
    Post-training quantization is widely used to compress large neural networks, and rotation-based methods such as QuaRot, SpinQuant, and FlatQuant are effective for real-valued transformer models.
    Dual-valued (hypercomplex) networks use dual-number arithmetic for parameter efficiency, but they raise two PTQ questions that are absent in real-valued models: how to define a FlatQuant-style transformation in dual algebra, and how to quantize the coupled real and dual branches.
    We introduce Two-Matrix Transformation (TMT), a post-training quantization method that extends FlatQuant as a dual-linear reparameterization with learnable matrices $P_r$ and $Q_d$.
    On dual BERT W3A3, quantizing the real and dual branches with separate activation quantizers is the single largest factor, adding $\NUMciDirectSepGainFive$ Avg-5 points over a joint quantizer (95\% CI $\NUMciDirectSepGainFiveLow$--$\NUMciDirectSepGainFiveHigh$).
    On top of this branch-aware quantizer, attention-only TMT reaches $\NUMstdTmtAttnSepAvgFive$ Avg-5 under task-standard metrics, improving over direct-inverse FlatQuant by $\NUMciTmtDirectSepGainFive$ points (95\% CI $\NUMciTmtDirectSepGainFiveLow$--$\NUMciTmtDirectSepGainFiveHigh$); QuaRot- and SpinQuant-style baselines remain competitive within limited-seed uncertainty.
\end{abstract}

\section{Introduction}

Quantization is a standard compression method for deploying transformer models such as BERT~\cite{devlin2019bert} under tight memory and compute budgets, typically reducing activations and weights to 4 or even 3 bits~\cite{xiao2023smoothquant,lin2024awq,frantar2022gptq,badri2023hqq}.
A central challenge is that activation outliers---a small fraction of channels or tokens with disproportionately large magnitudes---destabilize quantization and inflate error on the remaining bulk of the distribution.

One line of work addresses this challenge by \emph{rotating} activations and weights before quantization, using rotations that are random, calibrated, or structured for inference efficiency~\cite{ashkboos2024quarot,liu2024spinquant,hu2025ostquant,sun2024flatquant,lin2024duquant}.

Although rotation-based quantization has been extensively developed for real-valued networks, it has not been adapted to \emph{dual-valued} (hypercomplex) networks, which replace each weight and activation with a pair $(X_r, X_d)$ obeying dual-number arithmetic.
Dual networks admit more compact representations than their real counterparts~\cite{kozlov2022dual,pavlov2023generalization,kozlov2023learning}, but the coupling between the real and dual parts introduces two separate design questions: whether the transformation itself is valid in dual algebra, and whether the real and dual branches should share the same activation quantizer.
These questions motivate both algebraically structured transformations and branch-aware quantization baselines.

We introduce \textbf{Two-Matrix Transformation (TMT)}, a rotation-based PTQ method for dual networks.
The paper contributes a block-matrix derivation of a parameterized transformation compatible with dual algebra, which reduces to the branch-wise FlatQuant-style special case when $Q_d=0$ and $P_r=I$; a Kronecker-factorized parameterization with learnable $P_r$ and $Q_d$ calibrated by reconstruction and quantization-error terms; and a factorial dual-BERT study of transformation choice and real/dual activation quantizer granularity.
At W3A3, separate real/dual activation quantization accounts for most of the measured improvement, and attention-only TMT gives the highest Avg-5 row in our standard-metric comparison.

\section{Related Work}

\subsection{Quantization}

Rotation-based PTQ methods address activation outliers by applying output-preserving transformations before quantization.
QuaRot~\cite{ashkboos2024quarot} uses random Hadamard rotations; SpinQuant~\cite{liu2024spinquant} learns rotations with Cayley SGD; DuQuant~\cite{lin2024duquant} combines rotations with channel permutations for extreme outliers; FlatQuant~\cite{sun2024flatquant} uses a Kronecker decomposition to reduce transformation overhead; OSTQuant~\cite{hu2025ostquant} optimizes orthogonal and scaling transforms with a quantization-space objective; and QuIP\#~\cite{tseng2024quipsharp} uses incoherence and lattice codebooks for high-compression LLM quantization.
These methods differ in how the transformation is chosen and parameterized, but they are formulated for real-valued tensors.

Other PTQ work improves reconstruction, scaling, or hardware alignment instead of the rotation itself.
SmoothQuant~\cite{xiao2023smoothquant} migrates activation outliers into weights; OmniQuant~\cite{shao2023omniquant} calibrates weight and activation transformations; TEQ~\cite{li2023teq} learns equivalent transformations for quantization; RPTQ~\cite{lin2023rptq} reorders channels to reduce quantization difficulty; LLM.int8()~\cite{dettmers2022llmint8} isolates large activation features for mixed-precision matrix multiplication; ZeroQuant~\cite{yao2022zeroquant} combines post-training quantization with layer-wise knowledge distillation; GPTQ~\cite{frantar2022gptq} and AWQ~\cite{lin2024awq} optimize weight quantization; CBQ~\cite{ding2023cbq} jointly optimizes adjacent layers; and MergeQuant~\cite{wang2025mergequant} aligns quantization steps with integer kernels.
For encoder models, Q-BERT~\cite{shen2020qbert} and I-BERT~\cite{kim2021ibert} show that BERT quantization can require architecture- and arithmetic-aware treatment.
These approaches define real-valued baselines for comparison, but they do not address the real/dual coupling that appears in dual-number layers.

\subsection{Dual Algebra}

Hypercomplex neural networks extend real-valued architectures to algebras such as complex numbers~\cite{trabelsi2018deep}, quaternions~\cite{parcollet2019quaternion,tay2019lightweight}, and more general hypercomplex systems~\cite{zhang2021beyond,grassucci2022phnns}, often trading one dimension of expressivity for a factor-of-$n$ reduction in parameter count.
Among these, \emph{dual networks}~\cite{kozlov2022dual,pavlov2023generalization,kozlov2023learning} are built on the dual algebra $\mathbb{D} = \{a + \eps b \mid a, b \in \mathbb{R},\; \eps^2 = 0\}$, in which each weight and activation is a pair $(X_r, X_d)$.

The defining constraint $\eps^2 = 0$ makes the multiplication rule simpler than in the quaternion case: $(X_r + \eps X_d)(W_r + \eps W_d) = X_r W_r + \eps (X_d W_r + X_r W_d)$.
This structure propagates through linear layers and non-linearities, effectively coupling two parallel tensors $X_r$ and $X_d$ at every layer.
Because the dual term combines both $X_d W_r$ and $X_r W_d$, quantization error in either part can affect the same output component.
This coupling calls for calibration methods that specify both the dual-valued transformation and the quantizer used for each branch.

\section{Method}
\label{sec:method}

For an isolated dual-linear layer, dual algebra allows an exactly equivalent transformation to be inserted into the linear map in addition to the real-valued rotation used by FlatQuant.
TMT parameterizes this transformation with two learnable matrices, one for refining the real-part rotation and one for calibrating the coupled dual part.
The construction therefore extends FlatQuant to the dual-valued setting while preserving the isolated layer output in full precision; network-level equivalence also requires all graph consumers of transformed activations to be handled consistently.

We denote dual activations and weights as

\begin{equation}
    X = X_r + \eps X_d = (X_r, X_d),\quad X_{r, d}\in\RR^{t \times c},
\end{equation}

\begin{equation}
    W = W_r + \eps W_d = (W_r, W_d),~ W_{r, d}\in\RR^{c \times o}
\end{equation}

The corresponding linear layer is

\begin{equation}
    XW = X_r W_r + \eps (X_d W_r + X_r W_d)
\end{equation}

Equivalently, let $\rho(A_r+\eps A_d)=\left(\begin{smallmatrix}A_r&A_d\\0&A_r\end{smallmatrix}\right)$ denote the real block representation of a dual matrix.
Then $\rho(XW)=\rho(X)\rho(W)$, i.e.,

\begin{equation}\label{eq:dual-linear-matrix}
    \rho(XW) = \begin{pmatrix}
    X_r W_r & X_d W_r + X_r W_d\\
    0 & X_r W_r
  \end{pmatrix}
\end{equation}

\begin{figure}[t]
    \centering
    \scriptsize
    \fbox{\begin{minipage}{0.94\columnwidth}
    \textbf{Original:} $(X_r,X_d)$, $(W_r,W_d)$\\
    \textbf{TMT activations:} $X'_r=X_rQ_r$, $X'_d=X_dQ_r+X_rQ_d$\\
    \textbf{Activation quantizer:} joint $q_{\mathrm{joint}}$ or branch-specific $q_r,q_d$\\
    \textbf{Weights:} $W'_r=Q_r^{-1}W_r$, $W'_d=Q_r^{-1}W_d-Q_r^{-1}Q_dQ_r^{-1}W_r$
    \end{minipage}}
    \caption{TMT reparameterizes an isolated dual-linear layer, then varies whether transformed activations share a joint real/dual quantizer or use branch-specific quantizers.}
    \label{fig:tmt-schematic}
\end{figure}

\paragraph{Two-Matrix Transformation.}
The block-matrix form suggests an equivalent transformation that preserves the dual algebraic structure.
Figure~\ref{fig:tmt-schematic} summarizes the data path.
We insert between activations and weights a product of two block matrices of the same triangular form, constrained so that their product is the identity transformation, as shown in Eq.~\eqref{eq:equivalent-transform-generic}.
For generic matrices $Q_i\in\RR^{c\times c}$, the constraints are $Q_1Q_3=I$ and $Q_1Q_4+Q_2Q_3=0$; in finite dimension this also requires $Q_1$ and $Q_3$ to be invertible.

\begin{figure*}[!t]
    \begin{equation}\label{eq:equivalent-transform-generic}
        \rho(XW) = \begin{pmatrix}
        X_r & X_d\\
        0 & X_r
      \end{pmatrix} \underbrace{\begin{pmatrix}
        Q_1 & Q_2\\
        0 & Q_1
      \end{pmatrix} \begin{pmatrix}
        Q_3 & Q_4\\
        0 & Q_3
      \end{pmatrix}}_{\left(\begin{smallmatrix}I & 0 \\ 0 & I\end{smallmatrix}\right)} \begin{pmatrix}
        W_r & W_d\\
        0 & W_r
      \end{pmatrix}
    \end{equation}
\end{figure*}

Equation~\eqref{eq:equivalent-transform-parametrized} gives a concrete algebraic parameterization: $Q_r \in GL(c)$ is invertible (orthogonal in the rotation special case) and $Q_d\in\RR^{c\times c}$.
Setting $Q_d \hm= 0$ gives a branch-wise real transform; with the later decomposition $Q_r=P P_r$, the FlatQuant baseline is recovered when additionally $P_r=I$, so $Q_r=P$.

\begin{figure*}[!t]
    \begin{equation}\label{eq:equivalent-transform-parametrized}
        \rho(XW) = \begin{pmatrix}
        X_r & X_d\\
        0 & X_r
      \end{pmatrix} \underbrace{\begin{pmatrix}
        Q_r & Q_d\\
        0 & Q_r
      \end{pmatrix} \begin{pmatrix}
        Q_r^{-1} & -Q_r^{-1} Q_d Q_r^{-1}\\
        0 & Q_r^{-1}
      \end{pmatrix}}_{\left(\begin{smallmatrix}I & 0 \\ 0 & I\end{smallmatrix}\right)} \begin{pmatrix}
        W_r & W_d\\
        0 & W_r
      \end{pmatrix}
    \end{equation}
\end{figure*}

\paragraph{Proposition: isolated-layer equivalence.}
For any $Q_r\in GL(c)$ and any $Q_d\in\RR^{c\times c}$, the block matrix
\[
    A(Q_r,Q_d)=\begin{pmatrix}Q_r & Q_d\\0 & Q_r\end{pmatrix}
\]
is invertible with
\[
    A(Q_r,Q_d)^{-1}=\begin{pmatrix}Q_r^{-1} & -Q_r^{-1}Q_dQ_r^{-1}\\0 & Q_r^{-1}\end{pmatrix}.
\]
Therefore inserting $A(Q_r,Q_d)A(Q_r,Q_d)^{-1}$ inside an isolated dual-linear map leaves the full-precision output unchanged.
This proposition is a local reparameterization statement; it does not imply that an arbitrary network graph remains equivalent if only one branch of a shared activation is transformed.

The formula can be viewed as the formula of a linear layer with \emph{transformed activations} (Eq.~\eqref{eq:activation-two-matrix-transformation}) and \emph{weights} (Eq.~\eqref{eq:weight-two-matrix-transformation}):

\begin{multline}\label{eq:activation-two-matrix-transformation}
  \rho(X') = \begin{pmatrix}
    X_r & X_d\\
    0 & X_r
  \end{pmatrix} \begin{pmatrix}
    Q_r & Q_d\\
    0 & Q_r
  \end{pmatrix} = \\ = \begin{pmatrix}
    X_r Q_r & X_d Q_r + X_r Q_d\\
    0       & X_r Q_r
  \end{pmatrix}
\end{multline}

\begin{equation}
\label{eq:weight-two-matrix-transformation}
\begin{aligned}
  W'_r &= Q_r^{-1} W_r,\\
  W'_d &= Q_r^{-1} W_d - Q_r^{-1} Q_d Q_r^{-1} W_r .
\end{aligned}
\end{equation}

In the activation transform of Eq.~\eqref{eq:activation-two-matrix-transformation}, $Q_d$ affects only the dual block through the additive term $X_r Q_d$.
We therefore train $Q_d$ to reduce the quantization error of the transformed dual activation $X_d Q_r \hm+ X_r Q_d$.
One possible motivation is to reduce large-magnitude components in this transformed dual part.

For a same-shape binary mask $M$ marking large-magnitude entries of $X_dQ_r$, this motivating objective can be written as

\begin{equation}
    \min_{Q_d}\ \bigl\|M\odot (X_r Q_d + X_d Q_r)\bigr\|_F^2 .
\end{equation}

This objective gives one tail-shaping motivation for $Q_d$ under a chosen definition of large-magnitude components in $X_d Q_r$.
However, reducing tail magnitude alone does not directly optimize the quantized representation.
Instead, we target the quantization residual induced by the grid used for the transformed activations.

Let $q_d^{\mathrm{fix}}$ denote the dequantized value under the fixed calibration grid estimated for $X_dQ_r$.
The resulting surrogate objective for improving the \emph{quantizability} of $X_d$ is

\begin{equation}
    \min_{Q_d}\ \Bigl\|X_r Q_d + \bigl[X_d Q_r - q_d^{\mathrm{fix}}(X_d Q_r)\bigr]\Bigr\|_F^2 .
\end{equation}

This fixed-grid surrogate encourages $X_r Q_d \hm\approx q_d^{\mathrm{fix}}(X_d Q_r) \hm- X_d Q_r$, so that the transformed dual part is closer to the quantized value of $X_d Q_r$ under the calibration quantizer.
Because the actual dynamic quantizer is recomputed after transformation, we evaluate this intuition empirically and do not treat it as a proved mechanism.
The real part must also be calibrated, because the final layer output depends on both components.

Let $P$ denote the base FlatQuant rotation.
We can introduce a new trainable matrix by decomposing $Q_r$ into a product of two invertible matrices:

\begin{equation}
    Q_r = P P_r
\end{equation}

The admissible TMT family requires $P\in GL(c)$ and $P_r\in GL(c)$, so that $Q_r=P P_r\in GL(c)$ and the inverse in Eq.~\eqref{eq:weight-two-matrix-transformation} exists.

\paragraph{Relation to FlatQuant.}
When $Q_d = 0$ and $P_r = I$, Equations~\eqref{eq:activation-two-matrix-transformation} and~\eqref{eq:weight-two-matrix-transformation} reduce to $X' = X\,P$ and $W' = P^{-1} W$, the natural dual branch-wise analogue of FlatQuant's single real-valued rotation.
In this sense, TMT can be viewed as a minimal extension of FlatQuant to the dual-valued setting: the matrix $Q_d$ adds an additional learnable dual-part transformation per affected layer, and the decomposition $Q_r = P\,P_r$ refines the real-part rotation with a learnable post-multiplier $P_r$.
This should be distinguished from a branch-wise FlatQuant baseline that keeps the FlatQuant transform but assigns separate activation quantizers to the real and dual branches.
That baseline is dual-aware in quantization granularity, but it does not instantiate the single coupled dual-valued transformation in Equations~\eqref{eq:activation-two-matrix-transformation}--\eqref{eq:weight-two-matrix-transformation}.
As in FlatQuant, the calibrated matrices are folded into $W'_r,W'_d$ after calibration; deployment does not add a separate TMT operator beyond the activation-transform and fusion path used by the FlatQuant-style rotation.
The FlatQuant special case is the starting point of our TMT-family ablation (Appendix Table~\ref{tab:ablation}): full TMT adds $\NUMfullDelta$ points over direct-inverse FlatQuant on the unweighted four-task average and $\NUMimdbDeltaFull$ points on IMDb.
We further isolate the two algebraic components in Table~\ref{tab:algebra-components}; both $Q_d$-only and $P_r$-only variants improve over direct-inverse FlatQuant, but neither fully matches the best full or attention-only TMT cells.

For clarity, for $s>0$, integer zero point $z$, and integer range $[a,b]$, let
\[
\begin{aligned}
q_{s,z,[a,b]}(Z)
&=s\bigl(\operatorname{clip}_{[a,b]}(\operatorname{round}(Z/s)+z)\\
&\hspace{1.1cm}-z\bigr),
\end{aligned}
\]
with rounding and clipping applied elementwise; $q$ denotes the dequantized tensor.
In our experiments, $s$ and $z$ are estimated over the chosen calibration axis; for activations, per-token means that $s$ and $z$ are estimated independently for each token/row over the feature axis.

Our factorial experiments separate the transformation family from the activation quantizer applied after transformation.
Let $T$ denote the transformation that maps $(X_r,X_d)$ to $(X'_r,X'_d)$.
For FlatQuant direct and SVD cells, $T$ is the same real-valued Kronecker rotation applied branch-wise.
For TMT, $T$ is the coupled dual transform already defined above:
\begin{equation}
    X'_r = X_r Q_r,\qquad X'_d = X_d Q_r + X_r Q_d .
\end{equation}
Joint activation quantization concatenates the branches along the feature axis and estimates one per-token quantizer over the resulting $2c$ features,
\begin{equation}
    (\hat X_r,\hat X_d)=\operatorname{split}_{\mathrm{br}}\!\left(q_{\mathrm{joint}}^{\mathrm{token}}\!\left(\operatorname{concat}_{\mathrm{br}}(X'_r,X'_d)\right)\right),
\end{equation}
whereas separate activation quantization estimates independent per-token quantizers over the real and dual $c$-feature branches,
\begin{equation}
    \hat X_r = q_r^{\mathrm{token}}(X'_r),\qquad \hat X_d = q_d^{\mathrm{token}}(X'_d).
\end{equation}
The transformed weights and dual-linear algebra are unchanged.
Thus, TMT with separate activation quantization still uses the coupled $Q_r,Q_d$ transform; only the factorization of the activation quantizer changes.

For the real part, $P$ plays the same role as the base orthogonal rotation in QuaRot or FlatQuant, while the learnable post-multiplier $P_r$ adapts the transformed real activation $X_r P$ to the quantization grid.
We therefore train $P_r$ to minimize the quantization error of $X_r$.

The corresponding real-part objective is

\begin{equation}
    \bigl\|X_r P P_r - \quant(X_r P P_r)\bigr\|_F^2 \to \min_{P_r}
\end{equation}

This encourages $X_r Q_r \hm\approx \quant(X_r Q_r)$.

The algebraic transformation contains an invertible real-part matrix $P_r$ and a dual-part matrix $Q_d$.
In the full algebraic statement, $Q_d$ is arbitrary in $\RR^{c\times c}$; in our implementation, both $P_r$ and $Q_d$ are restricted to a Kronecker-factorized family of two smaller matrices, which, in turn, can be decomposed by SVD.
(For example, $P \hm= L \otimes R = (U_l \Sigma_l V_l^T) \otimes (U_r \Sigma_r V_r^T)$).
For $P_r$, the factors are required to be invertible; for $Q_d$, no invertibility is required and zero entries on the diagonal factors are allowed.
This keeps the parameterization aligned with the Kronecker structure used by FlatQuant.

Compared with FlatQuant, the calibration objective keeps the original layer reconstruction loss and adds quantization-error terms for $X_r$ and $X_d$.
The additional trainable variables are $P_r$ and $Q_d$, each represented with the same Kronecker/SVD machinery used for the base rotation.

\section{Experiments}

We initialize the dual-specific matrix $Q_d$ with scale $\alpha$ as

\begin{equation}
    Q_d = \bigl(U_l \diag(\sqrt \alpha) V_l^T\bigr) \otimes \bigl(U_r \diag(\sqrt \alpha) V_r^T\bigr)
\end{equation}

where $\alpha > 0$ controls the initial magnitude of the dual transform.
Unless stated otherwise, experiments use a dual-valued BERT sequence-classification model: the BERT encoder scaffold~\cite{devlin2019bert} with encoder linear projections replaced by dual-linear maps~\cite{kozlov2022dual}, whose hidden vectors have real and dual branches following Eq.~\eqref{eq:dual-linear-matrix}.
The scaffold is BERT-base sized ($12$ layers, hidden size $768$, $12$ heads) and each encoder projection carries $384$ features per branch, giving $65.8$M parameters against $108.3$M for the real-valued counterpart.
We use per-task fine-tuned dual checkpoints as-is and do not retrain them.
We apply post-training W3A3 quantization to all linear layers.
Weights use symmetric per-channel quantization; activations use asymmetric dynamic per-token quantization; calibration uses $128$ C4 samples~\cite{raffel2020exploring} with sequence length $128$.
Calibration optimizes the transformation matrices with AdamW for $15$ epochs at batch size $4$ under a cosine-annealing schedule, with base learning rate $10^{-5}$ for the FlatQuant rotation matrices.
The Kronecker and SVD parameterization utilities are adapted from the publicly released FlatQuant implementation~\cite{sun2024flatquant}.
The FlatQuant baselines use either direct inverse matrix computation or SVD factors for the Kronecker multipliers.
For TMT, we sweep $\alpha \in \{0.001, 0.01, 0.1, 1\}$ and set the learning rate for TMT matrices to $10$, $1$, or $0.1$ times the FlatQuant rotation-matrix learning rate.
For the main factorial comparison, we vary both transformation family (FlatQuant direct, FlatQuant SVD, TMT full, TMT attention-only, and TMT FFN-only) and activation-quantizer granularity (joint or separate real/dual).
The final comparison additionally includes controlled dual-network adaptations of QuaRot-style random rotations, a SpinQuant-style learned real rotation, and a SmoothQuant-style diagonal scaling baseline under the same evaluation surface; these are not full reproductions of the original systems.
We also retain a zero-dual sanity setting that removes the quantized dual activation and weight branches.

All FlatQuant and TMT variants within a comparison use the same calibration data, optimizer, and number of calibration steps; only the indicated parameterization, sublayer group, or hyperparameter is varied. The SpinQuant-style baseline keeps its original Cayley-SGD recipe.
In attention-only and FFN-only rows, only the placement of the TMT transform changes; the same set of linear layers is quantized.
The single-seed sensitivity sweep over the seven GLUE classification tasks we use (MNLI matched and mismatched shown separately; STS\mbox{-}B is a regression task and WNLI is degenerate, so both are excluded) is reported in Appendix~\ref{appendix:sensitivity}.
The sublayer-placement ablation in Appendix Table~\ref{tab:ablation} reports three-seed mean $\pm$ standard deviation on the four-task subset MRPC, QNLI, QQP, and SST-2 from GLUE~\cite{wang2019glue}, with RTE shown separately and MNLI-m, MNLI-mm, and IMDb~\cite{maas2011learning} reported in additional three-seed columns.
Cross-subset aggregates are summarized in Table~\ref{tab:aggregates}, algebra-component isolation is reported in Table~\ref{tab:algebra-components}, and the standard-metric branch-aware comparison is reported in Table~\ref{tab:branch-factorial}.
The final standard-metric table uses the conventional metric for each task: CoLA uses Matthews correlation, MRPC and QQP use the average of accuracy and F1, and the remaining GLUE tasks use accuracy; IMDb uses accuracy as its primary metric and also exports F1 and balanced accuracy for audit.
Comparison runs export predictions and logits, enabling the paired confidence intervals reported below.

\section{Results and Discussion}

The primary BERT result is the standard-metric branch-aware comparison in Table~\ref{tab:branch-factorial}.
Separate real/dual activation quantization is the largest W3A3 effect we measure: for direct-inverse FlatQuant alone, it adds $\NUMciDirectSepGainFive$ Avg-5 points over joint activation quantization under task-standard metrics (95\% CI $\NUMciDirectSepGainFiveLow$--$\NUMciDirectSepGainFiveHigh$, $n=10$ seed aggregates).
TMT adds further gains when paired with this branch-specific quantizer.
Attention-only TMT with separate activation quantization reaches $\NUMstdTmtAttnSepAvgFive$ Avg-5, improving over direct-inverse FlatQuant with the same quantizer by $\NUMciTmtDirectSepGainFive$ points (95\% CI $\NUMciTmtDirectSepGainFiveLow$--$\NUMciTmtDirectSepGainFiveHigh$, $n=10$).

Additional real-rotation baselines are competitive.
Attention-only TMT with separate activation quantization is the highest Avg-5 row in the BERT comparison, but its margins over QuaRot random separate ($\NUMciTmtQuarotGainFive$ points, limited-seed paired interval $[\NUMciTmtQuarotGainFiveLow, \NUMciTmtQuarotGainFiveHigh]$) and SpinQuant-style real rotation ($\NUMciTmtSpinGainFive$ points, limited-seed paired interval $[\NUMciTmtSpinGainFiveLow, \NUMciTmtSpinGainFiveHigh]$) are within three-seed uncertainty.
The ranking is heterogeneous across tasks: SpinQuant is nominally highest on Avg-4 but shows large IMDb seed variance, TMT full is highest on IMDb, and QuaRot random separate is the closest Avg-5 competitor.
In the uniform-accuracy factorial, the zero-dual sanity setting falls to $\NUMzeroDualAvg$ Avg-4 and $\NUMzeroDualAvgFive$ Avg-5, which shows that the dual branch affects accuracy overall, although SST-2 alone does not collapse under zero-dual evaluation.

\begin{table}[t]
    \centering
    \small
    \caption{BERT W3A3 standard-metric comparison, values in percent. The $n$ column gives the number of seeds used for the row aggregate. Avg-4 is MRPC, QNLI, QQP, and SST-2; Avg-5 adds IMDb. MRPC and QQP use the average of accuracy and F1; the other listed tasks use accuracy. Separate activation quantization means separate real and dual activation quantizers after the indicated transform.}
    \label{tab:branch-factorial}
    \resizebox{\columnwidth}{!}{%
    \begin{tabular}{lcccc}
        \hline
        Configuration & $n$ & Avg-4 & Avg-5 & IMDb \\
        \hline
        FlatQuant direct, joint        & 10 & \NUMstdDirectJointAvg & \NUMstdDirectJointAvgFive & \NUMstdDirectJointImdb \\
        FlatQuant direct, separate     & 10 & \NUMstdDirectSepAvg   & \NUMstdDirectSepAvgFive & \NUMstdDirectSepImdb \\
        TMT full, separate             & 3  & \NUMstdTmtFullSepAvg  & \NUMstdTmtFullSepAvgFive & \textbf{\NUMstdTmtFullSepImdb} \\
        TMT attention, separate        & 10 & \NUMstdTmtAttnSepAvg  & \textbf{\NUMstdTmtAttnSepAvgFive} & \NUMstdTmtAttnSepImdb \\
        TMT FFN, separate              & 3  & \NUMstdTmtFfnSepAvg   & \NUMstdTmtFfnSepAvgFive & \NUMstdTmtFfnSepImdb \\
        QuaRot random, separate        & 3  & \NUMstdQuarotSepAvg   & \NUMstdQuarotSepAvgFive & \NUMstdQuarotSepImdb \\
        SpinQuant real rot., separate  & 3  & \textbf{\NUMstdSpinSepAvg} & \NUMstdSpinSepAvgFive & \NUMstdSpinSepImdb \\
        SmoothQuant diag., separate    & 3  & \NUMstdSmoothSepAvg   & \NUMstdSmoothSepAvgFive & \NUMstdSmoothSepImdb \\
        \hline
    \end{tabular}
    }
\end{table}

We use the W3A3 single-seed sensitivity sweep only for hyperparameter selection; the full grid is reported in Appendix~\ref{appendix:sensitivity}.
The sublayer-placement and bitwidth tables use uniform accuracy averages; Table~\ref{tab:branch-factorial} is the standard-metric comparison used to rank methods.
On the four-task subset of Appendix Table~\ref{tab:ablation}, full TMT improves the W3A3 unweighted accuracy average by $\NUMfullDelta$ points over direct-inverse FlatQuant ($\NUMfullAvg$ vs.\ $\NUMfqDirectAvg$); attention-only TMT improves it by $\NUMattnDelta$ points ($\NUMattnAvg$), the largest gain in the TMT rows.

Table~\ref{tab:bitwidth} extends the four-task average across bitwidth levels, exposing three regimes.
At W4A4 and above, all cells land close to the full-precision baseline ($82.03$), and the high-bit factorial comparison shows only small differences.
At W4A4 and W4A8, the best TMT and FlatQuant cells differ by less than $0.1$ points.
The high-bit results are near-saturated: separate activation quantization gives a large gain at W3A3 but a near-zero or negative change at W4A8.
At W3A3 (three-seed), the spread between cells widens to $3.7$ points and TMT separates from FlatQuant on the four-task average beyond seed standard deviation on QNLI and SST-2.
At W2A2 (three-seed), all cells collapse to within $2$ points of one another and into the random-prediction range (the unweighted four-task random-prediction expectation is approximately $46$--$50\%$, depending on the task balance); no calibration method we evaluate recovers usable accuracy at this bitwidth.
Within the bitwidths and seeds we evaluate, W3A3 is the regime where dual-aware and branch-aware quantization changes the results most.
We additionally probe the asymmetric W2A4 regime on one seed of QNLI and SST-2: QNLI collapses to random-prediction range, while SST-2 partially survives and favors attention-only TMT; this two-task probe is only suggestive and is omitted from Table~\ref{tab:bitwidth}.

\begin{table*}[t]
    \centering
    \small
    \caption{Unweighted four-task average (MRPC, QNLI, QQP, SST-2) for five sublayer-placement cells across bitwidths. This table uses joint activation quantization. W3A3, W2A2, W4A4, and W4A8 are three-seed means for all five configurations; W8A8 is a sanity point. The asymmetric W2A4 probe is discussed in prose.}
    \label{tab:bitwidth}
    \begin{tabular}{lccccc}
        \hline
        Configuration              & W8A8   & W4A8   & W4A4   & W3A3   & W2A2   \\
        \hline
        FlatQuant, direct inverse  & 82.00  & \NUMwFourAEightDirectAFour  & \NUMwFourAFourDirectAFour  & 74.69  & 48.93  \\
        FlatQuant, SVD             & 82.07  & \NUMwFourAEightSvdAFour  & \NUMwFourAFourSvdAFour  & 73.00  & 49.74  \\
        TMT, attention only        & 82.13  & \NUMwFourAEightAttnAFour  & \NUMwFourAFourAttnAFour  & 76.65  & 49.60  \\
        TMT, FFN only              & 81.93  & \NUMwFourAEightMlpAFour  & \NUMwFourAFourMlpAFour  & 76.24  & 48.11  \\
        TMT, full                  & 82.00  & \NUMwFourAEightFullAFour  & \NUMwFourAFourFullAFour  & 75.89  & 49.12  \\
        \hline
        FP (W16A16)                & 82.03  & 82.03  & 82.03  & 82.03  & 82.03  \\
        \hline
    \end{tabular}
\end{table*}

\section{Ablation Study}

To understand which design choices matter for dual-valued W3A3 quantization, we conduct four additional analyses on BERT W3A3.
First, a \emph{sublayer-placement ablation} decomposes the TMT improvement across BERT sublayer types (attention vs.\ feed-forward) and compares two parameterizations of the FlatQuant baseline, addressing the question: which layer group benefits most from the dual-specific transformation?
Second, an \emph{algebra-component isolation} freezes either $P_r$ or $Q_d$ to test whether one matrix alone explains the gain.
Third, \emph{mechanism diagnostics} measure per-branch activation quantization error.
Fourth, a \emph{sensitivity sweep} over the two TMT hyperparameters---the dual-init scale $\alpha$ and the learning-rate scale for $Q_d$---characterizes the robustness of the method to its main knobs.

\subsection{Sublayer-placement ablation}
\label{sec:sublayer-placement}

Appendix Table~\ref{tab:ablation} reports five configurations on a four-task GLUE subset (MRPC, QNLI, QQP, SST-2), each averaged over three seeds: two FlatQuant parameterizations of the Kronecker matrices (direct inverse vs.\ SVD) and three TMT variants that apply the dual-specific transformation to attention sublayers only, feed-forward sublayers only, or both.
We additionally report RTE as a separate low-resource column---excluded from the main average because the small RTE training set produces high seed-to-seed variance and an inverted ordering---and three further three-seed columns: MNLI-m, MNLI-mm, and IMDb.
IMDb is a non-GLUE binary sentiment classification benchmark with $25$K training examples; on IMDb, full TMT improves over direct-inverse FlatQuant by $\NUMimdbDeltaFull$ points ($\NUMimdbFull$ vs.\ $\NUMimdbFqDirect$) and attention-only TMT by $\NUMimdbDeltaAttn$ points, the largest IMDb gain within the TMT family.
The full-precision IMDb accuracy of the dual-BERT checkpoint is $\NUMimdbFp\%$, so the W3A3 TMT cells remain far below FP even though they recover part of the loss introduced by direct-inverse FlatQuant.
A separate appendix table reports the same cells on CoLA; we exclude CoLA from the main analysis because the dual-BERT full-precision checkpoint we use predicts the majority class on CoLA dev, so quantization-induced movements on this task reflect checkpoint behavior more than calibration quality (see Limitations and Appendix~\ref{appendix:full-ablation}).

The two FlatQuant parameterizations land within $1.7$ points of each other on the four-task average ($\NUMfqDirectAvg$ vs.\ $73.00$) but disagree strongly on QNLI: the SVD variant loses $10.6$ points on QNLI relative to the direct variant ($65.01$ vs.\ $75.61$).
We retain this row for transparency only: a follow-up rerun with prediction export reproduced a much weaker SVD path on QNLI, QQP, and IMDb.

Applying TMT to every sublayer raises the four-task average to $\NUMfullAvg$, a gain of $\NUMfullDelta$ points over the direct-inverse FlatQuant baseline.
Restricting TMT to attention sublayers alone reaches $\NUMattnAvg$ ($+\NUMattnDelta$); restricting it to feed-forward sublayers alone reaches $76.24$ ($+1.55$).
The decomposition is not uniform across tasks: full TMT leads on QNLI ($77.18$, beyond seed std), ties within seed std on MRPC and QQP, and is dominated on SST-2, where attention-only TMT ($79.40$) exceeds full TMT ($74.24$) by more than five points.
On the RTE outlier column, none of the TMT cells improves over direct-inverse FlatQuant ($53.55$); the inverted ordering on RTE is consistent with the small training set of this task amplifying calibration noise.
The SST-2 result and the RTE inversion show that adding the dual-specific transformation in feed-forward sublayers can interfere with the attention component on some tasks.

Within Appendix Table~\ref{tab:ablation}, the largest TMT gains concentrate on IMDb, SST-2, QNLI, and QQP; the effect is not uniform across tasks.
On MRPC, RTE, and the MNLI matched/mismatched splits, TMT either ties within seed standard deviation or is dominated by FlatQuant, which points to task heterogeneity rather than a pure training-size law.
The FlatQuant-SVD cell leads MNLI-m in this table ($70.16$), but the follow-up SVD rerun is not consistent on the central QNLI/QQP/IMDb checks.

\begin{table}[t]
    \centering
    \small
    \caption{Cross-subset aggregates of Appendix Table~\ref{tab:ablation}. Avg-4 is MRPC/QNLI/QQP/SST-2; Avg-7 adds RTE/MNLI-m/MNLI-mm; Avg-8 adds IMDb. Avg-4 is retained as the stable main ablation subset. Per-column leaders are bolded.}
    \label{tab:aggregates}
    \begin{tabular}{lccc}
        \hline
        Configuration               & Avg-4                  & Avg-7                       & Avg-8                       \\
        \hline
        FlatQuant, direct inverse   & $\NUMfqDirectAvg$      & $\NUMavgSevenFqDirect$      & $\NUMavgEightFqDirect$      \\
        FlatQuant, SVD              & 73.00                  & $\NUMavgSevenFqSvd$         & $\NUMavgEightFqSvd$         \\
        TMT, attention only         & $\mathbf{\NUMattnAvg}$ & $\mathbf{\NUMavgSevenTmtAttn}$ & $\mathbf{\NUMavgEightTmtAttn}$ \\
        TMT, FFN only               & 76.24                  & $\NUMavgSevenTmtMlp$        & $\NUMavgEightTmtMlp$        \\
        TMT, full                   & $\NUMfullAvg$          & $\NUMavgSevenTmtFull$       & $\NUMavgEightTmtFull$       \\
        \hline
    \end{tabular}
\end{table}

\subsection{Algebra-component isolation}

Table~\ref{tab:algebra-components} isolates the two matrices introduced by the TMT derivation within the TMT family.
The $Q_d$-only variant freezes $P_r$ to identity and keeps the dual-part transformation trainable; the $P_r$-only variant freezes $Q_d$ to zero and keeps the real-part refinement trainable.
Both isolated variants improve over direct-inverse FlatQuant on Avg-4 and Avg-5: $Q_d$-only reaches $\NUMqdOnlyAvg$ on Avg-4 and $\NUMqdOnlyAvgFive$ on Avg-5, while $P_r$-only reaches $\NUMprOnlyAvg$ and $\NUMprOnlyAvgFive$.
These results show that the TMT-family gain is not explained by a single isolated matrix.
Neither isolated variant fully matches attention-only TMT on Avg-5 or IMDb, so the two algebraic degrees of freedom remain useful within the TMT parameterization.

\begin{table}[t]
    \centering
    \small
    \caption{Algebra-component isolation at BERT W3A3, values in percent. Avg-4 is MRPC/QNLI/QQP/SST-2; Avg-5 adds IMDb. All rows use three seeds. $Q_d$-only freezes $P_r=I$; $P_r$-only freezes $Q_d=0$.}
    \label{tab:algebra-components}
    \begin{tabular}{lccc}
        \hline
        Configuration               & Avg-4 & Avg-5 & IMDb \\
        \hline
        FlatQuant, direct inverse   & \NUMfqDirectAvg & \NUMavgFiveFqDirect & \NUMimdbFqDirect \\
        TMT, full                   & \NUMfullAvg     & \NUMavgFiveTmtFull  & \NUMimdbFull     \\
        TMT, attention only         & \textbf{\NUMattnAvg} & \textbf{\NUMavgFiveTmtAttn} & \textbf{\NUMimdbAttn} \\
        TMT, $Q_d$ only             & \NUMqdOnlyAvg   & \NUMqdOnlyAvgFive   & \NUMqdOnlyImdb   \\
        TMT, $P_r$ only             & \NUMprOnlyAvg   & \NUMprOnlyAvgFive   & \NUMprOnlyImdb   \\
        \hline
    \end{tabular}
\end{table}

\subsection{Mechanism diagnostics}

The diagnostic runs captured $\NUMdiagRows$ rows across the W3A3 cells.
For transformed activations $X'_r,X'_d\in\RR^{t\times c}$ and quantized activations $\hat X_r,\hat X_d$, we report normalized branch errors $E_r=(tc)^{-1}\|X'_r-\hat X_r\|_F^2$ and $E_d=(tc)^{-1}\|X'_d-\hat X_d\|_F^2$, plus $E_{\mathrm{comb}}=(2tc)^{-1}\|\operatorname{concat}_{\mathrm{br}}(X'_r,X'_d)-\operatorname{concat}_{\mathrm{br}}(\hat X_r,\hat X_d)\|_F^2$.
Separate activation quantization reduces $E_{\mathrm{comb}}$ by $\NUMdiagFullMseDrop$--$\NUMdiagAttnMseDrop\%$ across direct FlatQuant, full TMT, and attention-only TMT.
This reduction is concentrated in the real branch: $E_r$ drops from roughly $0.065$--$0.068$ to roughly $0.020$, while $E_d$ is similar or slightly worse.
Appendix Table~\ref{tab:mechanism-diagnostics} shows that this comes with a branch-specific scale change: separate quantization roughly halves the real-branch activation scale while leaving the dual-branch scale close to the joint value, with negligible saturation in all cells.
For TMT rows, the residual-alignment diagnostics are populated, but the cosine is near zero and the learned dual term is small relative to the residual.

\paragraph{Practical choice.}

Full TMT is the configuration directly motivated by the block-matrix derivation in Section~\ref{sec:method}.
Among TMT variants, attention-only is our W3A3 choice: it is the best TMT Avg-5 row with separate activation quantization, close to FFN-only, and on the SST-2 W3A3 seed-0 resource benchmark it is costlier than direct-inverse FlatQuant but much cheaper than full TMT.
This is a calibration-cost observation; we did not measure inference speedup. Timings and memory are reported in Limitations.
Across all baselines, Table~\ref{tab:branch-factorial} shows that the W3A3 accuracy ranking is close once QuaRot- and SpinQuant-style baselines are included, and we do not benchmark resource cost for those baselines.

\paragraph{Transfer to dual RoFormer.}
We also run a dual RoFormer transfer matrix using the RoFormer encoder and rotary-position scaffold~\cite{su2021roformer} with the same dual-linear replacement: nine tasks, six W3A3 quantized cells, and three seeds per cell (Appendix~\ref{appendix:roformer-transfer}).
Attention-only TMT with separate quantization is again the aggregate winner, reaching $\NUMrofAttnSepCore$ on Core-5, $\NUMrofAttnSepGlue$ on GLUE-8, and $\NUMrofAttnSepAll$ on All-9, but gains over direct-inverse FlatQuant separate are modest ($\NUMrofDeltaCore$, $\NUMrofDeltaGlue$, and $\NUMrofDeltaAll$ points) and several FP checkpoints are weak.
We use this as checkpoint-limited transfer evidence.

\subsection{Sensitivity to hyperparameters}
\label{sec:sensitivity}

Appendix Table~\ref{tab:performance} sweeps $\alpha \in \{0.001,0.01,0.1,1\}$ and $Q_d$ learning-rate scale in $\{0.1,1,10\}$; the selected setting is $\alpha=\NUMbestAlpha{}$ and scale \NUMbestLrScale{}, with the central grid within ${\sim}1$ point and degradation mainly at extremes.

\section{Conclusion}

We introduced Two-Matrix Transformation, a post-training quantization method for dual-valued neural networks that extends FlatQuant through an isolated-layer-equivalent block-matrix transform with learnable $P_r$ and $Q_d$.
On BERT W3A3, attention-only TMT with separate activation quantization improves over direct-inverse FlatQuant with the same quantizer by $\NUMciTmtDirectSepGainFive$ Avg-5 points with a confidence interval above zero.
The results separate two claims: TMT gives a dual-algebra transformation, and branch-aware activation quantization is the main practical factor in this aggressive low-bit regime.
QuaRot- and SpinQuant-style baselines remain competitive within three-seed uncertainty, so we frame TMT as complementary to branch-aware quantization; dual RoFormer transfer matches this ordering with smaller, checkpoint-limited gains.

\section*{Limitations}

\paragraph{Empirical scope.}
The evidence is centered on dual-valued BERT and W3A3, where the dual-aware changes are largest.
The full-precision dual checkpoints were obtained externally, and we neither control nor document the recipe used to train the dual base, so every comparison here is conditional on these fixed checkpoints.
RoFormer transfer has the same aggregate winner but weak checkpoints: the dual RoFormer scaffold is much smaller than dual BERT ($4$ layers, hidden size $512$), and FP/W16A16 is weak on QNLI ($57.17$), RTE ($48.01$), MNLI-m ($53.01$), and MNLI-mm ($52.12$), while CoLA is constant at $69.13$ across RoFormer cells.
We do not use RoFormer to claim architecture-level generality, and we report no RoFormer resource or mechanism diagnostics.
High-bit W4A4/W4A8 differences are near-saturated; W8A8 and W2A4 remain sanity probes.
The main aggregates exclude CoLA because the dual-BERT FP checkpoint predicts label $1$ for all $1043$ CoLA dev examples (accuracy $69.13\%$, majority baseline, MCC $0.0$), and they exclude RTE because its small training set yields high seed variance and an inverted ordering.

\paragraph{Baseline and resource scope.}
The SVD-factorized FlatQuant path is kept only for transparency because a prediction-export rerun reproduced weak QNLI, QQP, and IMDb SVD results instead of the earlier higher numbers.
The QuaRot, SpinQuant, and SmoothQuant rows are controlled dual-network adaptations under the same calibration surface, not full system reproductions.
During calibration, TMT adds raw tensor parameters over direct FlatQuant: about $297.5$M for full TMT, $56.7$M for attention-only, and $240.8$M for FFN-only on BERT-base; effective free variables depend on the Kronecker/SVD parameterization.
On one SST-2 W3A3 seed-0 benchmark on a single consumer-grade GPU with 11GB of memory, direct/attention/full joint calibration takes $10.97/37.84/81.69$ minutes and separate-mode calibration takes $9.32/27.42/49.84$ minutes; attention-only is therefore costlier than direct FlatQuant but substantially cheaper than full TMT in this implementation.
The timings come from consumer-grade hardware and should not be extrapolated to current datacenter accelerators.

\paragraph{Mechanism scope.}
Diagnostics show lower quantization error for branch-aware activation quantization, but they do not establish learned residual alignment or activation-tail reshaping.
They also do not establish that TMT changes activation tails systematically; mechanism claims beyond this point require layer-wise distribution and error-causal analyses.

\section*{Ethics Statement}

\paragraph{Uneven degradation under compression.}
Aggressive low-bit quantization does not degrade quality uniformly across tasks, and our own results document this: the cell ordering inverts on RTE relative to the four main tasks, attention-only and full TMT diverge by more than five points on SST-2 while moving together on QNLI, and every configuration we evaluate collapses into the random-prediction range at W2A2.
A practitioner who selects a configuration on a single aggregate metric can therefore deploy a model that is broken on individual slices of the data.
Where such slices correspond to populations or use cases of unequal importance, uniform-looking averages can mask unequal harm, so we recommend per-task, and where possible per-subgroup, evaluation after quantization rather than reliance on an aggregate score.

\paragraph{Degenerate behaviour behind aggregate accuracy.}
The full-precision dual-BERT checkpoint we use predicts a single class for all $1043$ CoLA dev examples, reaching an accuracy equal to the majority-class baseline at Matthews correlation $0.0$ (Appendix~\ref{appendix:full-ablation}).
This is a concrete instance of a general deployment risk: post-quantization accuracy alone does not distinguish a functioning classifier from a degenerate one, and audits of the predicted label distribution are needed alongside headline metrics.

\paragraph{Compute and energy.}
Calibration is a one-time cost, but it is not free: a single configuration takes between $9.32$ and $81.69$ minutes on a single consumer-grade GPU with 11GB of memory in our implementation, and the full factorial grid, sensitivity sweep, and transfer study multiply this across bitwidths, seeds, and tasks.
We did not track aggregate energy use.
Against this, the method targets a reduction in the recurring cost of inference, which in deployment typically dominates one-off calibration; we report calibration timings so that this trade-off can be assessed rather than assumed.

\paragraph{Inherited properties of external checkpoints.}
The full-precision dual-valued checkpoints were obtained externally and we neither control nor document the recipe used to train them.
Any biases or failure modes inherited from that training are outside our control and were not measured here; our results characterize what quantization does to these checkpoints, not the social properties of the checkpoints themselves.
All data used are existing public English benchmarks, which we use unmodified and do not redistribute.

\makeatletter
\unless\ifacl@anonymize
\section*{Acknowledgments}

The authors from MIL~Team are grateful to Vladislav Stetsyuk, Sasha Kulagina, and Viktoriya Yanaeva for their help and support at every stage of this project.
\fi
\makeatother

\FloatBarrier
\bibliography{custom}

\appendix

\section{Sublayer-placement ablation table}
\label{appendix:sublayer-placement}

Table~\ref{tab:ablation} reports the full sublayer-placement ablation on dual BERT at W3A3, discussed in Section~\ref{sec:sublayer-placement}: two FlatQuant parameterizations and three TMT placements, each averaged over three seeds, on the four-task subset used for Avg-4 together with the RTE, MNLI-m, MNLI-mm, and IMDB columns reported separately.
CoLA is omitted here and reported in Appendix~\ref{appendix:full-ablation} for the checkpoint-degeneracy reasons given in Limitations.

\begin{table*}[ht]
    \centering
    \small
    \caption{Sublayer-placement ablation on BERT W3A3; cells are mean $\pm$ standard deviation over three seeds. Avg-4 is the unweighted mean of MRPC, QNLI, QQP, and SST-2. RTE is reported separately and excluded from Avg-4; MNLI-m, MNLI-mm, and IMDb are additional three-seed columns. Cross-subset aggregates are summarized in Table~\ref{tab:aggregates}, and CoLA is reported in Appendix~\ref{appendix:full-ablation}. Column-wise best values are bolded where the lead over the next-best cell exceeds one standard deviation; the Avg-4 leader is bolded unconditionally.}
    \label{tab:ablation}
    \resizebox{\textwidth}{!}{%
    \begin{tabular}{lcccccccccc}
        \hline
        Configuration               & MRPC            & QNLI                    & QQP            & SST-2                   & Avg-4              & RTE                       & MNLI-m                  & MNLI-mm                  & IMDb                  \\
        \hline
        FlatQuant, direct inverse   & 69.12$\pm$0.92  & 75.61$\pm$0.40          & 81.50$\pm$0.08 & 72.52$\pm$0.35          & $\NUMfqDirectAvg$  & 53.55$\pm$1.96            & \NUMfqDirectMnliM       & \NUMfqDirectMnliMm       & \NUMfqDirectImdb       \\
        FlatQuant, SVD              & 68.55$\pm$0.58  & 65.01$\pm$0.22          & 82.36$\pm$0.08 & 76.07$\pm$0.92          & 73.00              & 46.57$\pm$0.51            & \NUMfqSvdMnliM          & \NUMfqSvdMnliMm          & \NUMfqSvdImdb          \\
        TMT, attention only         & 68.22$\pm$0.46  & 75.98$\pm$0.65          & 83.00$\pm$0.08 & \textbf{79.40}$\pm$0.24 & $\mathbf{\NUMattnAvg}$ & 52.35$\pm$1.28        & \NUMtmtAttnMnliM        & \NUMtmtAttnMnliMm        & \NUMtmtAttnImdb        \\
        TMT, FFN only               & 68.87$\pm$0.35  & 76.15$\pm$0.21          & 82.87$\pm$0.18 & 77.06$\pm$1.56          & 76.24              & 48.86$\pm$1.23            & \NUMtmtMlpMnliM         & \NUMtmtMlpMnliMm         & \NUMtmtMlpImdb         \\
        TMT, full                   & 69.04$\pm$0.12  & \textbf{77.18}$\pm$0.30 & 83.10$\pm$0.14 & 74.24$\pm$1.03          & $\NUMfullAvg$      & 51.62$\pm$1.47            & \NUMtmtFullMnliM        & \NUMtmtFullMnliMm        & \NUMtmtFullImdb        \\
        \hline
    \end{tabular}%
    }
\end{table*}

\section{Single-seed sensitivity sweep}
\label{appendix:sensitivity}

Table~\ref{tab:performance} reports the single-seed grid used to select $\alpha=\NUMbestAlpha{}$ and learning-rate scale \NUMbestLrScale{} for the main W3A3 ablations.
Avg-7 excludes CoLA and matches the ranking used in Section~\ref{sec:sensitivity}; CoLA is shown only for completeness.

\begin{table*}[ht]
    \centering
    \caption{Single-seed W3A3 sensitivity sweep on dual BERT. Direct is FlatQuant with direct inverse matrix computation; SVD is FlatQuant with SVD factors for Kronecker multipliers. TMT rows are identified by their dual-init scale $\alpha$ and TMT learning-rate scale. Per-column bold marks the maximum and italic marks the minimum across the sweep rows.}
    \label{tab:performance}
    \resizebox{\textwidth}{!}{%
    \begin{tabular}{lccccccccc}
        \hline
        Model & cola & mnli-m & mnli-mm & mrpc & qnli & qqp & rte & sst2 & Avg-7 \\
        \hline
        FP (W16A16) & 69.13 & 76.72 & 77.62 & 69.36 & 84.46 & 87.66 & 57.76 & 86.47 & 77.15 \\
        \hline
        FlatQuant, direct & \textit{32.69} & 67.35 & 39.10 & 68.14 & 76.63 & 81.60 & 51.99 & 72.02 & 65.26 \\
        FlatQuant, SVD & 44.01 & \textbf{70.23} & 37.78 & 68.14 & 64.62 & 82.42 & 48.38 & \textbf{77.64} & 64.17 \\
        \hline
        TMT ($\alpha=0.001$, $s=10$) & 56.76 & 69.38 & 38.69 & 68.87 & 76.37 & \textbf{83.37} & 48.01 & 73.74 & 65.49 \\
        TMT ($\alpha=0.01$, $s=10$) & 53.31 & 68.52 & 37.66 & 68.14 & \textbf{77.76} & 83.18 & \textbf{54.87} & 73.39 & \textbf{66.22} \\
        TMT ($\alpha=0.1$, $s=10$) & 48.61 & 69.22 & 38.39 & 67.65 & 75.93 & 83.23 & 49.46 & 74.31 & 65.46 \\
        TMT ($\alpha=1$, $s=10$) & 52.83 & 63.60 & 33.73 & 68.63 & 63.21 & 77.35 & 54.51 & 75.69 & 62.39 \\
        \hline
        TMT ($\alpha=0.001$, $s=1$) & 45.64 & 68.75 & 38.86 & 69.85 & 75.18 & 83.08 & \textit{46.21} & 73.05 & 65.00 \\
        TMT ($\alpha=0.01$, $s=1$) & 43.05 & 69.36 & 38.65 & 68.63 & 75.03 & 83.07 & 49.46 & 73.17 & 65.34 \\
        TMT ($\alpha=0.1$, $s=1$) & 44.49 & 69.24 & 39.07 & 68.87 & 75.12 & 82.97 & 48.38 & 73.05 & 65.24 \\
        TMT ($\alpha=1$, $s=1$) & 41.90 & 61.39 & 35.49 & 68.63 & 61.56 & 77.50 & 48.74 & 71.90 & 60.74 \\
        \hline
        TMT ($\alpha=0.001$, $s=0.1$) & 44.87 & 69.16 & 38.74 & \textbf{70.59} & 74.70 & 83.20 & 50.18 & 72.94 & 65.64 \\
        TMT ($\alpha=0.01$, $s=0.1$) & 42.95 & 69.36 & \textbf{39.29} & 68.63 & 74.68 & 83.16 & 50.54 & 71.90 & 65.37 \\
        TMT ($\alpha=0.1$, $s=0.1$) & 43.72 & 69.44 & 38.54 & 70.34 & 74.34 & 83.19 & 47.65 & 70.07 & 64.80 \\
        TMT ($\alpha=1$, $s=0.1$) & 38.16 & 59.53 & 34.88 & 68.63 & 58.92 & 77.70 & 49.82 & 65.14 & 59.23 \\
        \hline
        TMT ($\alpha=1$, $s=100$) & \textbf{64.53} & \textit{32.81} & \textit{32.33} & \textit{49.02} & \textit{49.52} & \textit{50.41} & 47.29 & \textit{51.03} & \textit{44.63} \\
        \hline
    \end{tabular}%
    }
\end{table*}

\section{Dual RoFormer transfer}
\label{appendix:roformer-transfer}

Table~\ref{tab:roformer-transfer} reports the W3A3 transfer matrix on dual RoFormer.
The batch covers nine tasks, six quantized cells, and three seeds per quantized cell; the FP/W16A16 row is the corresponding full-precision checkpoint accuracy.
The same aggregate winner as on dual BERT appears, but the margins are smaller and several RoFormer checkpoints have weak FP accuracy, so we use this table as checkpoint-limited transfer evidence.

\begin{table}[t]
    \centering
    \small
    \caption{Dual RoFormer W3A3 transfer results, values in percent. Core-5 is MRPC, QNLI, QQP, SST-2, and IMDb; GLUE-8 is all GLUE tasks shown; All-9 adds IMDb to GLUE-8. Quantized rows use three seeds.}
    \label{tab:roformer-transfer}
    \resizebox{\columnwidth}{!}{%
    \begin{tabular}{lccc}
        \hline
        Configuration & Core-5 & GLUE-8 & All-9 \\
        \hline
        FP (W16A16) & \NUMrofFpCore & \NUMrofFpGlue & \NUMrofFpAll \\
        FlatQuant direct, joint & \NUMrofDirectJointCore & \NUMrofDirectJointGlue & \NUMrofDirectJointAll \\
        FlatQuant direct, separate & \NUMrofDirectSepCore & \NUMrofDirectSepGlue & \NUMrofDirectSepAll \\
        TMT full, joint & \NUMrofFullJointCore & \NUMrofFullJointGlue & \NUMrofFullJointAll \\
        TMT full, separate & \NUMrofFullSepCore & \NUMrofFullSepGlue & \NUMrofFullSepAll \\
        TMT attention, joint & \NUMrofAttnJointCore & \NUMrofAttnJointGlue & \NUMrofAttnJointAll \\
        TMT attention, separate & \textbf{\NUMrofAttnSepCore} & \textbf{\NUMrofAttnSepGlue} & \textbf{\NUMrofAttnSepAll} \\
        \hline
    \end{tabular}%
    }
\end{table}

\section{Mechanism diagnostic details}
\label{appendix:mechanism-diagnostics}

Table~\ref{tab:mechanism-diagnostics} expands the mechanism-diagnostic summary used in the main results discussion.
The main measured effect of separate real/dual activation quantization is a smaller real-branch quantizer scale and lower real-branch MSE; the dual-branch scale remains close to the joint scale.
The saturation fractions are near zero in all rows, and the TMT dual-term cosine remains close to zero, so these diagnostics point to quantizer-granularity mismatch, not clipping, tail suppression, or residual alignment.

\begin{table*}[ht]
    \centering
    \scriptsize
    \caption{BERT W3A3 mechanism diagnostics averaged over $216$ captured modules per row. $E_r$, $E_d$, and $E_{\mathrm{comb}}$ are activation quantization MSEs for real, dual, and concatenated branches. scale$_r$/scale$_d$ are activation quantizer scale means; sat. is saturation fraction. For TMT rows, $c$ is the learned dual additive term and $r$ is the dual quantization residual.}
    \label{tab:mechanism-diagnostics}
    \resizebox{\textwidth}{!}{%
    \begin{tabular}{llccccccccc}
        \hline
        Configuration & Act. quant. & $E_r$ & $E_d$ & $E_{\mathrm{comb}}$ & scale$_r$ & scale$_d$ & sat.$_r$ & sat.$_d$ & $\|c\|/\|r\|$ & cos$(c,r)$ \\
        \hline
        FlatQuant direct & joint    & 0.0666 & 0.0731 & 0.0698 & 0.8420 & 0.8420 & $2.7{\times}10^{-6}$ & $2.2{\times}10^{-5}$ & -- & -- \\
        FlatQuant direct & separate & 0.0203 & 0.0748 & 0.0475 & 0.4476 & 0.8398 & $2.6{\times}10^{-5}$ & $2.4{\times}10^{-5}$ & -- & -- \\
        TMT attention    & joint    & 0.0680 & 0.0765 & 0.0723 & 0.8516 & 0.8516 & $2.6{\times}10^{-6}$ & $2.1{\times}10^{-5}$ & 0.051 & -0.014 \\
        TMT attention    & separate & 0.0202 & 0.0757 & 0.0480 & 0.4478 & 0.8405 & $2.5{\times}10^{-5}$ & $2.4{\times}10^{-5}$ & 0.049 & -0.016 \\
        TMT full         & joint    & 0.0654 & 0.0725 & 0.0689 & 0.8356 & 0.8356 & $2.5{\times}10^{-6}$ & $2.5{\times}10^{-5}$ & 0.056 & -0.010 \\
        TMT full         & separate & 0.0203 & 0.0740 & 0.0471 & 0.4472 & 0.8342 & $2.9{\times}10^{-5}$ & $2.5{\times}10^{-5}$ & 0.055 & -0.010 \\
        \hline
    \end{tabular}%
    }
\end{table*}

\begin{table*}[ht]
    \centering
    \small
    \caption{Full sublayer-placement ablation on BERT W3A3 across six GLUE tasks (CoLA and RTE included), with the Avg-4 column carried over from Table~\ref{tab:ablation} unchanged. Cells are mean $\pm$ standard deviation over three seeds. CoLA values reflect a degenerate full-precision checkpoint (FP accuracy $= 69.13\% =$ dev majority-class baseline) and are reported here only for transparency; see Limitations. RTE shows an inverted cell ordering attributable to the small RTE training set; we exclude it from the main average.}
    \label{tab:full-ablation}
    \resizebox{\textwidth}{!}{%
    \begin{tabular}{lcccccccc}
        \hline
        Configuration               & CoLA                    & MRPC            & QNLI                    & QQP            & SST-2                   & RTE                     & Avg-4                  \\
        \hline
        FlatQuant, direct inverse   & 32.92$\pm$0.53          & 69.12$\pm$0.92  & 75.61$\pm$0.40          & 81.50$\pm$0.08 & 72.52$\pm$0.35          & 53.55$\pm$1.96          & $\NUMfqDirectAvg$      \\
        FlatQuant, SVD              & 42.38$\pm$2.08          & 68.55$\pm$0.58  & 65.01$\pm$0.22          & 82.36$\pm$0.08 & 76.07$\pm$0.92          & 46.57$\pm$0.51          & 73.00                  \\
        TMT, attention only         & 45.09$\pm$0.63          & 68.22$\pm$0.46  & 75.98$\pm$0.65          & 83.00$\pm$0.08 & \textbf{79.40}$\pm$0.24 & 52.35$\pm$1.28          & $\mathbf{\NUMattnAvg}$ \\
        TMT, FFN only               & 41.64$\pm$1.35          & 68.87$\pm$0.35  & 76.15$\pm$0.21          & 82.87$\pm$0.18 & 77.06$\pm$1.56          & 48.86$\pm$1.23          & 76.24                  \\
        TMT, full                   & \textbf{55.45}$\pm$1.95 & 69.04$\pm$0.12  & \textbf{77.18}$\pm$0.30 & 83.10$\pm$0.14 & 74.24$\pm$1.03          & 51.62$\pm$1.47          & $\NUMfullAvg$          \\
        \hline
    \end{tabular}%
    }
\end{table*}

\section{Full ablation including CoLA and RTE}
\label{appendix:full-ablation}

Table~\ref{tab:full-ablation} reports the same five sublayer-placement cells as Table~\ref{tab:ablation}, extended with CoLA and a re-statement of the RTE column.
We exclude CoLA from the four-task average in the main text because the dual-valued BERT full-precision checkpoint we use is degenerate on CoLA dev: an audit shows $1043$ predictions of label $1$ out of $1043$ examples, full-precision accuracy ($69.13\%$) equal to the dev-set majority-class baseline, and Matthews correlation $0.0$.
The high-bitwidth quantized accuracies ($\geq$W4A8) reproduce this same accuracy across all five cells, suggesting that CoLA does not provide a useful full-precision reference for this checkpoint.
Post-quantization accuracies at W3A3 drift either above the majority baseline (full TMT, $55.45$) or below it (FlatQuant direct, $32.92$) depending on calibration; because we have not audited per-class predictions for every W3A3 quantized cell, we treat these movements as checkpoint sensitivity, not evidence about dual-aware quantization quality.
We retain the CoLA column here for completeness.

The RTE column in Table~\ref{tab:full-ablation} reproduces the RTE column of Table~\ref{tab:ablation} so that the appendix table is self-contained.
On RTE, direct-inverse FlatQuant is the highest cell ($53.55$); none of the TMT variants improves over this baseline within seed standard deviation.
This inverted ordering relative to the four main tasks is consistent with the small training set of RTE ($2{,}490$ examples) amplifying calibration noise.

\end{document}